\documentclass{article}

\usepackage[T1]{fontenc}
\usepackage{microtype}
\usepackage{graphicx}
\usepackage{subcaption}
\usepackage{booktabs} % for professional tables
\usepackage{multirow}

\usepackage{hyperref}

\usepackage[preprint]{icml2027}

\usepackage{amsmath}
\usepackage{amssymb}
\usepackage{mathtools}
\usepackage{amsthm}
\usepackage{xcolor}
\usepackage{colortbl}
\usepackage[capitalize,noabbrev]{cleveref}

\definecolor{denseRow}{RGB}{246, 247, 249}
\definecolor{denseText}{RGB}{105, 112, 122}
\definecolor{glanceRow}{RGB}{235, 243, 252}

\makeatletter
\renewcommand{\printAffiliationsAndNotice}[1]{\global\icml@noticeprintedtrue%
  \stepcounter{@affiliationcounter}%
  {\let\thefootnote\relax\footnotetext{\hspace*{-\footnotesep}\ificmlshowauthors #1\fi%
      \forloop{@affilnum}{1}{\value{@affilnum} < \value{@affiliationcounter}}{%
        \textsuperscript{\arabic{@affilnum}}\ifcsname @affilname\the@affilnum\endcsname%
          \csname @affilname\the@affilnum\endcsname%
        \else
          {\bf AUTHORERR: Missing \textbackslash{}icmlaffiliation.}%
        \fi
      }.%
      \ \\
      \Notice@String
    }%
  }%
}
\makeatother

\newif\ifarxivversion
\arxivversiontrue

\icmltitlerunning{GlanceAttn: Glance-Compensated Sparse Attention for Video Diffusion}

\begin{document}

\twocolumn[
  \icmltitle{GlanceAttn: Glance-Compensated Sparse Attention for Video Diffusion}

  \begin{icmlauthorlist}
    \icmlauthor{Enhuai Liu}{sydney}
    \icmlauthor{Yunke Wang}{sydney}
    \icmlauthor{Chuyang Zhou}{sydney}
    \icmlauthor{Yutong Wang}{sydney}
    \icmlauthor{Chang Xu}{sydney}
  \end{icmlauthorlist}

  \icmlaffiliation{sydney}{University of Sydney}

  \icmlkeywords{Sparse Attention, Video Diffusion Transformers, Inference Acceleration}

  \vskip 0.3in
]

\printAffiliationsAndNotice{}

\begin{abstract}
Full 3D self-attention dominates the inference cost of Video Diffusion Transformers (DiTs).
Training-free sparse attention accelerates generation by computing exact attention on important token pairs and skipping or compensating for the rest.
Current compensated methods, however, go in two directions, each with its own flaw: block-sparse methods run fast on fixed GPU tiles but compensate each skipped block with the unweighted mean of its tokens, incurring much larger approximation error; cluster-sparse methods faithfully summarize similar tokens, but clustering and irregular tiles add overhead that consumes most of the speedup.
We introduce \textbf{GlanceAttn (Glance-Compensated Sparse Attention)}, which keeps fixed-size blocks and makes compensation query-aware at negligible cost: neighboring query blocks share one representative query that glances at each skipped block through a single exact softmax ($<0.3\%$ of dense FLOPs), pooling it into one Virtual KV that joins the exact blocks in the same online softmax pass.
In parallel, an offline solver fixes the density of every denoising step, layer, and head, so each sparse layer runs as a static CUDA Graph.
Across six video DiTs, GlanceAttn is the fastest and highest-PSNR sparse method on every model, at up to $2.51\times$ end-to-end speedup and $3.6$--$8.4\text{ dB}$ higher PSNR than block-sparse baselines, and it beats cluster-sparse methods in both speed and fidelity.
\end{abstract}

% =============================================================================
% MAIN SECTIONS
% =============================================================================
\section{Introduction}
\label{sec:intro}

\begin{figure}[t]
  \centering
  \includegraphics[width=\columnwidth]{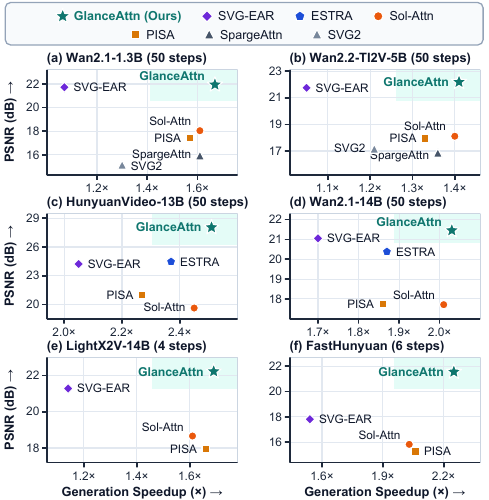}
  \vspace{-0.16in}
  \caption{\textbf{Speedup--PSNR trade-off} across model scales, backbones, and step regimes (251 VBench prompts, H200).
    Fixed-block baselines run fast at lower PSNR, clustering-based SVG-EAR and ESTRA preserve PSNR at higher runtime cost, and \textbf{GlanceAttn} reaches the upper-right frontier across all six models.}
  \label{fig:pareto}
\end{figure}

Video Diffusion Transformers (DiTs) such as Wan2.1 \citep{wan2025} and HunyuanVideo \citep{kong2024hunyuanvideo} generate videos with strong visual quality and temporal coherence~\citep{peebles2023scalable}, yet sampling a single 720p clip with a 13B--14B model still takes over 20 minutes on an H200 GPU.
A 5-second clip spans $75{,}000$ to $119{,}000$ spatiotemporal tokens, and full 3D self-attention scales quadratically with sequence length, occupying $50\%$--$80\%$ of denoising time.
Because retraining such large models is prohibitively expensive, training-free sparse attention offers a practical remedy: attention weights concentrate on a small fraction of token pairs, so exact attention is computed on the important pairs and the rest are skipped or compensated.

\begin{figure*}[t]
  \centering
  \includegraphics[width=\textwidth]{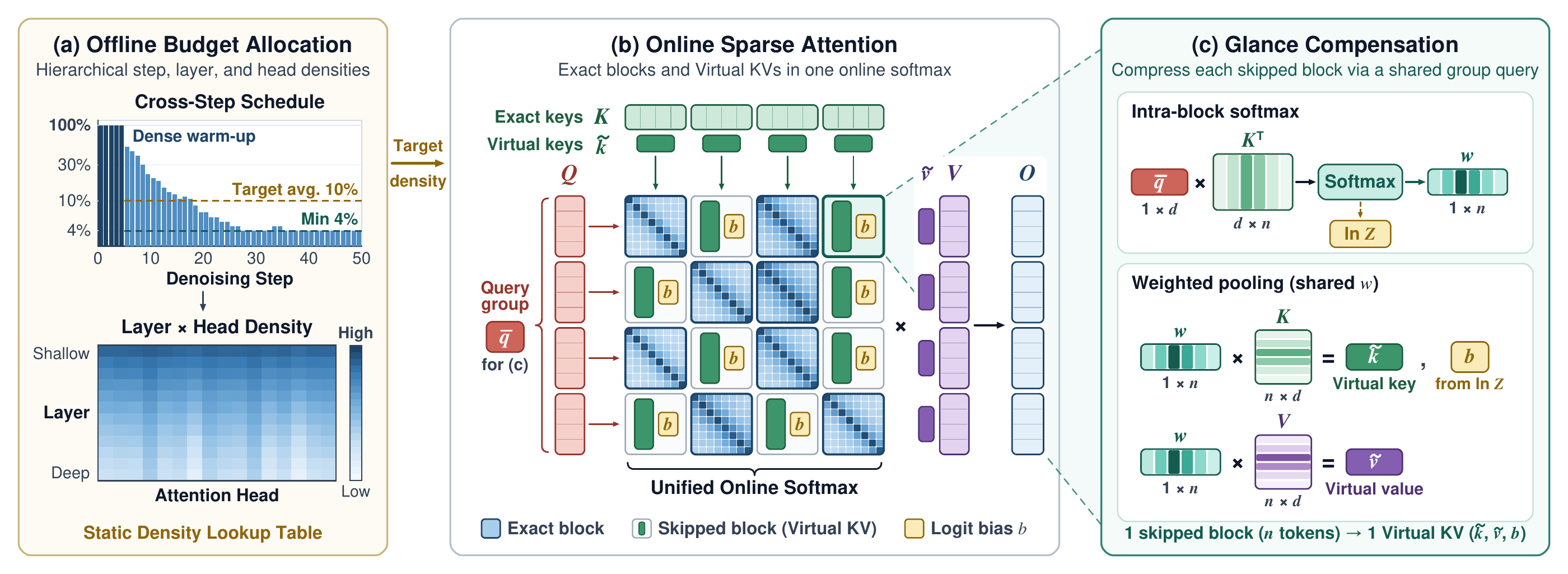}
  \vspace{-0.14in}
  \caption{\textbf{Overview of GlanceAttn.}
    \textbf{(a) Offline Budget Allocation:} A two-stage solver allocates target densities across steps, layers, and heads into a static table at zero online cost.
    \textbf{(b) Online Sparse Attention:} Each query block computes exact attention on selected key blocks and folds skipped blocks in as Virtual KVs within one softmax pass.
    \textbf{(c) Glance Compensation:} A shared group query $\bar{q}$ glances at each skipped block via one exact softmax over its $n$ keys, using weights $w$ and $\ln Z$ to pool $K, V$ into $(\tilde{k}, \tilde{v}, b)$.}
  \label{fig:overview}
\end{figure*}

How the skipped pairs are compensated decides the fidelity of sparse generation, and current methods go in two directions, each with its own flaw (Figure~\ref{fig:pareto}).
The first direction keeps fixed-size blocks aligned with GPU Tensor Core tiles and preserves fast GPU execution: SVG~\citep{xi2025svg} and SpargeAttn~\citep{zhang2025spargeattn} drop unselected blocks outright, distorting the softmax denominator, while Sol-Attn~\citep{li2026solattn} and PISA~\citep{li2026pisa} approximate each skipped block around its unweighted mean key and value.
The unweighted mean is query-agnostic: when a block straddles an object boundary or contains fast motion, only a few of its tokens match the query, so the mean key underestimates the block's attention mass and the mean value dilutes the matching tokens, incurring much larger approximation error.

The second direction groups similar tokens online before summarizing them, as in SVG2~\citep{yang2025svg2}, SVG-EAR~\citep{zhou2026svgear}, and ESTRA~\citep{liu2026estra}.
Because tokens within a cluster are similar, centroids summarize them faithfully, so selection and compensation stay accurate even at high sparsity.
The cost, however, is hardware efficiency: variable cluster sizes yield irregular tiles, and k-means, token permutation, and layout planning at every layer add runtime overhead and CPU--GPU synchronization; on moderate sequence lengths or few-step distilled models, this overhead erases most of the speedup from sparsity.

We ask a simple question: can compensation be made query-aware while the blocks stay fixed and regular?
Our starting point is that mean compensation is the first-order Taylor expansion of a skipped block's log-partition function around the zero query, which weights every token in the block equally (Sections~\ref{sec:method_setup}--\ref{sec:method_vkv}).
It is therefore accurate only when a query matches every token in the block equally.
\textbf{GlanceAttn (Glance-Compensated Sparse Attention)} (Figure~\ref{fig:overview}) keeps fixed-size blocks and the per-query cost of mean compensation, but moves the expansion point to a local group query.
Spatiotemporally adjacent query blocks attend to similar distant regions, so a small group of them shares one \emph{local group query}, the mean of its queries, which \emph{glances} at each skipped block through a single exact softmax at less than $0.3\%$ of dense attention FLOPs and pools it into one \emph{Virtual KV} $(\tilde{k}, \tilde{v}, b)$.
Because $\tilde{k}$ is the gradient of the block's log-partition function at the group query, the Virtual KV is exact there and adapts the block's log-weight linearly to each query in the group.
Each query block then attends to its exact blocks and Virtual KVs in one online softmax.

Accurate compensation is not sufficient: under a fixed compute budget, quality also depends on where that budget is spent.
Early denoising steps and shallow layers shape global layout and are sensitive to approximation error, whereas late steps and deep layers tolerate high sparsity, and sensitivity varies by over an order of magnitude even across the heads of one layer.
Uniform top-$k$ selection wastes compute on insensitive heads, score thresholds and top-$p$ rules make block counts unpredictable, and existing offline calibrations either freeze the mask or share one budget across steps or heads~\citep{yehezkel2026calibatt,li2026decoupattn,luo2026inputstable,xia2026allot}.
GlanceAttn decouples budget allocation from block selection. Because each head's error-versus-density curve is consistent across prompts, an offline \emph{static density table} fixes how many blocks every step, layer, and head evaluates, while the blocks themselves are chosen online on the GPU inside static CUDA Graphs.
The two components reinforce each other: the density table drives insensitive heads and late steps down to a few percent density, where almost every block is skipped and accurate block compensation matters most for preserving fine detail and motion.

Our contributions are summarized as follows:
\begin{itemize}
  \item \textbf{Glance Compensation.} We design a query-aware summary for each skipped block: one shared group query glances at the block through a single exact softmax and pools it into a single Virtual KV at $<0.3\%$ extra FLOPs.
  \item \textbf{Offline Per-Head Allocation.} We design a two-stage offline solver that fixes how many blocks every denoising step, layer, and head evaluates, so block selection stays content-dependent while each sparse layer runs as a static CUDA Graph.
  \item \textbf{Broad Speed and Quality Gains.} We demonstrate these gains across six video DiTs: GlanceAttn is the fastest sparse method on every model and achieves the best quality and fidelity, with up to $2.51\times$ end-to-end speedup and $3.6$--$8.4\text{ dB}$ higher PSNR than block-sparse baselines.
\end{itemize}

\section{Related Work}
\label{sec:related}

\textbf{Training-free video diffusion acceleration.}\hspace{0.5em}ODE solvers reduce the number of network evaluations needed for sampling~\citep{lu2022dpmsolver}, and feature caching reuses or forecasts activations across denoising steps~\citep{zhao2025pab,lv2024fastercache,kahatapitiya2025adacache,liu2024teacache,ma2025magcache,zhou2025easycache,liu2025taylorseer,liu2026d2cache}. At the operator level, FlashAttention reduces memory traffic for exact attention~\citep{dao2022flashattention,shah2024flashattention3}, SageAttention uses low-precision matrix multiplications~\citep{zhang2024sageattention}, and post-training quantization compresses video DiTs to 4-bit precision~\citep{wang2026pulsequant}.
GlanceAttn is complementary to these techniques.

\textbf{Sparse attention for video generation.}\hspace{0.5em}Trainable methods learn sparse patterns or compressed block tokens~\citep{yuan2025nsa,zhang2025vsa,zhang2026sla}; we focus on training-free methods.
Some reuse a fixed mask derived from spatiotemporal priors, offline input-independent calibration, or an early dense step~\citep{xi2025svg,zhang2025sta,chen2026sparsevdit,yehezkel2026calibatt,liu2026losa}.
Others score blocks online from current queries and keys via block pooling, antidiagonal sampling, low-resolution attention maps, or k-means clustering~\citep{zhang2025spargeattn,xu2025xattention,shen2025draftattention,ding2026draftattention2,xu2026abattention,silveria2025chipmunk,yang2025svg2}.
Methods that calibrate the budget offline share it either across denoising steps or across the heads of a layer~\citep{luo2026inputstable,xia2026allot}, while others vary it across steps but not across heads~\citep{zhang2026pasa,han2026icats}.
GlanceAttn precomputes per-step, per-layer, and per-head block counts offline while selecting active blocks online.

\textbf{Compensating for unselected interactions.}\hspace{0.5em}Recent methods approximate unselected contributions at every step~\citep{liu2025rectifiedspaattn,xu2026recap} or reuse residuals saved at dense refresh steps~\citep{chen2026mcsparse,xu2026recap}.
On fixed-size blocks, PISA expands each skipped block around its mean key under shared softmax normalization~\citep{li2026pisa}, and Sol-Attn scores queries against block-mean keys once and reuses the scores for both threshold selection and mean compensation in a single kernel~\citep{li2026solattn}.
Clustering-based methods group similar tokens online first: SVG-EAR pairs cluster means with error-aware routing~\citep{zhou2026svgear}, ESTRA selects keys per query cluster and refines cluster weights by key dispersion~\citep{liu2026estra}, and DecoupAttn combines cluster compensation with blocks fixed offline~\citep{li2026decoupattn}.
Other approaches include SparsePR, which fits a residual from a few exact query rows~\citep{taghavi2026sparsepr}, and SemCurve, which corrects skipped pages for key variance~\citep{xiao2026semcurve}.
For language-model pretraining, MuSe~\citep{mitchell2025muse} summarizes each key cluster into an attention-weighted mean computed at a k-means query centroid and adds a first-order correction per query.
GlanceAttn keeps fixed-size blocks and expands each skipped block around a local group query into one Virtual KV, keeping the expansion point close to the queries that read the block.
\ifarxivversion
Concurrent with our work, Spark-H3~\citep{tang2026sparkh3} independently arrives at the same first-order view and expands around one global mean query per head, whereas GlanceAttn expands around local group queries.
\fi

\section{Method}
\label{sec:method}

Block-sparse attention partitions tokens into fixed-size blocks aligned with GPU tiles, evaluates a small subset of key blocks per query block, and skips the rest.
Making it both fast and accurate requires answering two questions: how to approximate skipped blocks without distorting the output, and how to allocate the exact-block budget across steps, layers, and heads.
We first formulate block-sparse attention and show that mean compensation is a first-order Taylor expansion at the zero query (Section~\ref{sec:method_setup}).
\textbf{GlanceAttn} moves this expansion point to a local group query, turning each skipped block into a \emph{Virtual KV} folded into one online softmax pass (Figure~\ref{fig:overview}b--c; Section~\ref{sec:method_vkv}), and pairs it with an offline per-head density schedule executed inside static CUDA Graphs (Figure~\ref{fig:overview}a; Section~\ref{sec:method_budget}).

\subsection{Block-Sparse Attention and Mean Compensation}
\label{sec:method_setup}

Consider single-head attention over $L$ tokens with queries, keys, and values $q_t, k_i, v_i \in \mathbb{R}^d$ and scale $\alpha = 1/\sqrt{d}$.
Partitioning tokens into $B = \lceil L / n \rceil$ contiguous blocks of size $n$, let $\mathcal{B}_j \subset \{1, \dots, L\}$ denote the indices in block $j$, with $n_j = |\mathcal{B}_j|$.
Grouping the softmax over key blocks $j \in \{1, \dots, B\}$ decomposes exact attention $o_t$ for query $q_t$ into
{\allowdisplaybreaks
\begin{align}
  o_t &= \frac{\sum_{j=1}^{B} Z_j(q_t) \, v_j(q_t)}{\sum_{j=1}^{B} Z_j(q_t)}, \nonumber \\
  Z_j(q) &= \sum_{i \in \mathcal{B}_j} e^{\alpha \, q^\top k_i}, \qquad
  v_j(q) = \sum_{i \in \mathcal{B}_j} \frac{e^{\alpha \, q^\top k_i}}{Z_j(q)} v_i.
  \label{eq:block_decomp}
\end{align}}
Each key block $j$ thus enters $o_t$ solely through its partition weight $Z_j(q_t)$ and intra-block weighted value $v_j(q_t)$.

For each query block $a \in \{1, \dots, B\}$, block-sparse attention selects an active subset $\mathcal{S}_a \subset \{1, \dots, B\}$ for exact evaluation and skips blocks $j \notin \mathcal{S}_a$.
Dropping skipped blocks sets $Z_j(q_t) = 0$ for $j \notin \mathcal{S}_a$, shrinking the denominator of Eq.~\eqref{eq:block_decomp} and biasing $o_t$ toward $\mathcal{S}_a$.
Mean compensation~\citep{li2026solattn} instead represents each skipped block by its unweighted mean key $\bar{k}_j = \frac{1}{n_j}\sum_{i \in \mathcal{B}_j} k_i$ and value $\bar{v}_j = \frac{1}{n_j}\sum_{i \in \mathcal{B}_j} v_i$.
At the zero query $q = 0$, every token in $\mathcal{B}_j$ receives uniform weight $1/n_j$:
\begin{gather}
  \ln Z_j(0) = \ln n_j, \quad \nabla \ln Z_j(0) = \alpha \, \bar{k}_j, \quad v_j(0) = \bar{v}_j, \nonumber \\
  \ln Z_j(0) + q_t^\top \nabla \ln Z_j(0) = \alpha \, q_t^\top \bar{k}_j + \ln n_j.
  \label{eq:mean_taylor}
\end{gather}
Assigning skipped block $j$ log-weight $\alpha \, q_t^\top \bar{k}_j + \ln n_j$ and value $\bar{v}_j$ is therefore the first-order Taylor expansion of $\ln Z_j(q)$ around $q = 0$, paired with $v_j(0)$.
Because $q = 0$ favors no direction, this approximation degrades whenever tokens in $\mathcal{B}_j$ vary: by convexity of $\ln Z_j(q)$, the $q = 0$ tangent plane systematically underestimates $Z_j(q_t)$, while $\bar{v}_j$ mixes relevant tokens with irrelevant ones.
Variance corrections around $\bar{k}_j$~\citep{li2026pisa} remain centered at $q = 0$ and still pool values uniformly.

\subsection{Glance Compensation via Virtual KVs}
\label{sec:method_vkv}

To make compensation query-aware without evaluating all token pairs, GlanceAttn moves the expansion point from $q = 0$ to a local query.
When spatiotemporally adjacent tokens form contiguous blocks, queries in neighboring blocks attend to similar distant regions.
Grouping consecutive query blocks by $G$, we average the queries in group $g$ into one \emph{group query} $\bar{q}_g$, which \emph{glances} at each key block $j$ via one intra-block softmax (Figure~\ref{fig:overview}c):
\begin{align}
  Z_{g,j} &= \sum_{i \in \mathcal{B}_j} e^{\alpha \, \bar{q}_g^\top k_i}, \qquad
  w_{g,i} = \frac{e^{\alpha \, \bar{q}_g^\top k_i}}{Z_{g,j}}, \nonumber \\
  \tilde{k}_{g,j} &= \sum_{i \in \mathcal{B}_j} w_{g,i} k_i, \qquad
  \tilde{v}_{g,j} = \sum_{i \in \mathcal{B}_j} w_{g,i} v_i.
  \label{eq:intrablock_softmax}
\end{align}
Pooling both $\tilde{k}_{g,j}$ and $\tilde{v}_{g,j}$ with $w_{g,i}$ suppresses irrelevant tokens in $\mathcal{B}_j$, avoiding the value dilution of $\bar{v}_j$.

\begin{figure}[t]
  \centering
  \includegraphics[width=\columnwidth]{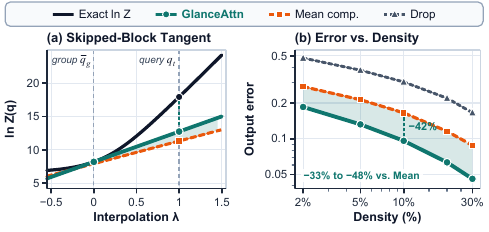}
  \vspace{-0.16in}
  \caption{\textbf{Geometry and accuracy of glance compensation.}
    \textbf{(a)} Along a line through $\bar{q}_g$ ($\lambda=0$) and $q_t$ ($\lambda=1$) on a skipped block, $\ln Z_j(q)$ is convex; GlanceAttn forms the supporting tangent at $\bar{q}_g$, closing most of the gap of mean compensation ($q=0$ tangent).
    \textbf{(b)} Relative output error under identical selected blocks across all $1{,}600$ heads of Wan2.1-14B.}
  \label{fig:glance_analysis}
\end{figure}

Because $\nabla \ln Z_j(\bar{q}_g) = \alpha \, \tilde{k}_{g,j}$, expanding $\ln Z_j(q)$ to first order around $\bar{q}_g$ adapts the block's log-weight linearly to each query $q_t$ in group $g$:
\begin{align}
  \ln \hat{Z}_{t,j} &= \ln Z_{g,j} + \alpha (q_t - \bar{q}_g)^\top \tilde{k}_{g,j}
   = \alpha \, q_t^\top \tilde{k}_{g,j} + b_{g,j}, \nonumber \\
  b_{g,j} &= \ln Z_{g,j} - \alpha \, \bar{q}_g^\top \tilde{k}_{g,j}.
  \label{eq:virtual_kv}
\end{align}
Each skipped block $j$ is thus compressed for group $g$ into one \emph{Virtual KV} $(\tilde{k}_{g,j}, \tilde{v}_{g,j}, b_{g,j})$ whose log-weight is exact at $\bar{q}_g$.
Replacing skipped blocks $j \notin \mathcal{S}_a$ in Eq.~\eqref{eq:block_decomp} with their Virtual KVs gives the attention output for query $q_t$ in block $a$ of group $g$ (Figure~\ref{fig:overview}b):
\begin{equation}
  \hat{o}_t = \frac{\sum_{j \in \mathcal{S}_a} Z_j(q_t) \, v_j(q_t) + \sum_{j \notin \mathcal{S}_a} \hat{Z}_{t,j} \, \tilde{v}_{g,j}}{\sum_{j \in \mathcal{S}_a} Z_j(q_t) + \sum_{j \notin \mathcal{S}_a} \hat{Z}_{t,j}}.
  \label{eq:unified_attn}
\end{equation}
Both sums accumulate in one online softmax pass by masking selected blocks $j \in \mathcal{S}_a$ (and padded entries) to $-\infty$ in the Virtual-KV sweep.
Building the Virtual-KV table costs $\frac{3}{2 n G}$ of dense attention FLOPs ($< 0.3\%$ for $n = 64, G = 8$), and the sweep visits $1/n$ as many key entries per skipped block as exact evaluation.

\textbf{Properties of the local tangent.}\hspace{0.5em}Since $\nabla^2 \ln Z_j(q)$ is $\alpha^2$ times the intra-block softmax covariance of $\{k_i\}_{i \in \mathcal{B}_j}$, $\ln Z_j(q)$ is convex everywhere.
Eq.~\eqref{eq:virtual_kv} is therefore a supporting tangent plane at $\bar{q}_g$ that never overestimates block weight in exact arithmetic ($\hat{Z}_{t,j} \le Z_j(q_t)$; Figure~\ref{fig:glance_analysis}a), preventing skipped blocks from overpowering exact ones.
Because the Taylor remainder grows quadratically with $\|q_t - \bar{q}_g\|$, keeping $\bar{q}_g$ local to adjacent blocks tracks $\ln Z_j(q_t)$ far better than expanding at $q = 0$ or a single global mean query per head, consistently cutting output error under identical selected blocks (Figure~\ref{fig:glance_analysis}b).

\subsection{Offline Budget Allocation and Static Execution}
\label{sec:method_budget}

\textbf{Online block selection.}\hspace{0.5em}Rather than score thresholds or top-$p$ rules with input-dependent block counts, GlanceAttn fixes an exact-block density $\delta_{s,l,h} \in (0, 1]$ offline for each step $s$, layer $l$, and head $h$, while choosing active blocks online.
Query block $a$ scores key blocks via block-mean inner products $S_{a,j} = \alpha \, \bar{q}_a^\top \bar{k}_j$~\citep{li2026solattn} and forms $\mathcal{S}_a$ from immediate neighbors ($|a - j| \le 1$), text blocks, and the top-$k_{l,h}$ remaining video blocks matching $\delta_{s,l,h}$, found on GPU by binary search without host synchronization.

\begin{figure}[t]
  \centering
  \includegraphics[width=\columnwidth]{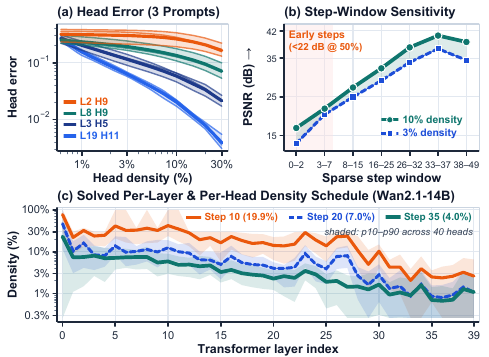}
  \vspace{-0.16in}
  \caption{\textbf{Offline budget allocation.}
    \textbf{(a)} Per-head error curves nearly coincide across three prompts while spanning $>10\times$ across heads (Wan2.1-1.3B).
    \textbf{(b)} Final PSNR when one step window is sparsified (others dense): early steps degrade sharply, while late steps tolerate $3\%$--$10\%$ density.
    \textbf{(c)} Solved schedule $\{\delta_{s,l,h}\}$ across all $40$ layers of Wan2.1-14B ($\rho = 0.10$).}
  \label{fig:budget_analysis}
\end{figure}

\textbf{Two-stage offline budget solver.}\hspace{0.5em}Sparsity sensitivity spans over an order of magnitude across heads, yet each head's error curve is nearly invariant across prompts (Figure~\ref{fig:budget_analysis}a).
We precompute $\{\delta_{s,l,h}\}$ once offline on a few calibration prompts in two stages (Figure~\ref{fig:overview}a).

In Stage~1, at representative steps $s$, we profile all $M$ heads $(l, h)$ over a log-spaced density grid $\mathcal{D}$ (including $\delta = 1$), recording mean squared relative error $E_{s,l,h}(\delta)$ and output-sensitivity weight $\omega_{s,l,h}$.
Allocating step budget $\beta_s$ solves
\begin{align}
  J_s(\beta_s) &= \min_{\{\delta_{l,h} \in \mathcal{D}\}} \sum_{l,h} \omega_{s,l,h}^2 \, E_{s,l,h}(\delta_{l,h}) \nonumber \\
  &\text{s.t.} \quad \frac{1}{M} \sum_{l,h} \delta_{l,h} \le \beta_s, \nonumber \\
  \delta_{l,h}^*(\mu) &= \arg\min_{\delta \in \mathcal{D}} \bigl[\omega_{s,l,h}^2 \, E_{s,l,h}(\delta) + \mu \, \delta\bigr],
  \label{eq:intra_step_opt}
\end{align}
with Lagrange multiplier $\mu \ge 0$ found by bisection.

In Stage~2, early steps establish global layout and degrade rapidly under sparsity, whereas late steps refine detail and tolerate high sparsity (Figure~\ref{fig:budget_analysis}b).
Keeping the first $T_{\text{warm}}$ steps dense ($\beta_s = 1$), we fit a monotonic step cost $c_s(\beta_s)$ as a power law of $J_s(\beta_s)$ from single-window sparse runs, and allocate $\{\beta_s\}$ under sparse-step budget $\rho$ and floor $\beta_{\min}$ via 1D dynamic programming:
\begin{align}
  &\min_{\{\beta_s \ge \beta_{\min}\}} \sum_{s=T_{\text{warm}}}^{T-1} c_s(\beta_s) \nonumber \\
  &\text{s.t.} \quad \frac{1}{T - T_{\text{warm}}} \sum_{s=T_{\text{warm}}}^{T-1} \beta_s \le \rho.
  \label{eq:cross_step_dp}
\end{align}
Evaluating Eq.~\eqref{eq:intra_step_opt} at each $\beta_s$ yields $\{\delta_{s,l,h}\}$, concentrating budget on early sparse steps, shallow layers, and sensitive heads while driving deep layers to minimal density (Figure~\ref{fig:budget_analysis}c).
Since $\{\beta_s\}$ transfers across backbones of equal step count, new models only need Stage~1 profiling.

% Placed here on Page 5 so LaTeX positions double-column Table 1 at the top of Page 6 above Section 4.1.
\begin{table*}[t]
  \caption{\textbf{Main results on small- and medium-scale video DiTs} (251 VBench prompts, H200; first 5 steps dense, initial layers dense for most baselines; density includes warm-up).
    \textbf{Bold}: best; \underline{underline}: second best (Dyn.: closer to Dense).}
  \label{tab:main_small}
  \centering
  \begingroup
  \footnotesize
  \setlength{\tabcolsep}{2.5pt}
  \renewcommand{\arraystretch}{1.05}
  \setlength{\aboverulesep}{0pt}
  \setlength{\belowrulesep}{0pt}
  \begin{tabular}{l ccc ccc ccccccc}
    \toprule
    \multirow{2}{*}{\textbf{Method}}
      & \multicolumn{3}{c}{\textbf{Efficiency}}
      & \multicolumn{3}{c}{\textbf{Dense Fidelity}}
      & \multicolumn{7}{c}{\textbf{VBench Quality ($\times 100$)}} \\
    \cmidrule(lr){2-4} \cmidrule(lr){5-7} \cmidrule(lr){8-14}
      & Dens. & Time (s) & Speedup
      & PSNR$\uparrow$ & SSIM$\uparrow$ & LPIPS$\downarrow$
      & Subj.$\uparrow$ & BG$\uparrow$ & Motion$\uparrow$ & Dyn. & Aesth.$\uparrow$ & Imag.$\uparrow$ & Flicker$\uparrow$ \\
    \midrule
    \multicolumn{14}{l}{\textbf{Wan2.1-1.3B} \textit{(480$\times$832, 81 frames, 50 steps)}} \\
    \midrule
    \rowcolor{denseRow}
    \textcolor{denseText}{Dense} & \textcolor{denseText}{100\%} & \textcolor{denseText}{67.2} & \textcolor{denseText}{1.00$\times$} & \textcolor{denseText}{--} & \textcolor{denseText}{--} & \textcolor{denseText}{--} & \textcolor{denseText}{93.87} & \textcolor{denseText}{95.94} & \textcolor{denseText}{98.03} & \textcolor{denseText}{72.22} & \textcolor{denseText}{68.49} & \textcolor{denseText}{65.87} & \textcolor{denseText}{97.30} \\
    SpargeAttn & 22.0\% & \underline{41.7} & \underline{1.61$\times$} & 15.90 & 0.571 & 0.384 & 91.67 & 95.19 & 97.32 & \textbf{70.83} & 62.35 & 61.30 & 96.61 \\
    Sol-Attn & 23.8\% & \underline{41.7} & \underline{1.61$\times$} & 18.05 & 0.658 & 0.267 & 92.50 & 95.58 & 97.70 & \textbf{73.61} & 65.67 & 63.92 & 97.02 \\
    PISA & 21.7\% & 42.9 & 1.57$\times$ & 17.43 & 0.645 & 0.291 & 92.58 & 95.56 & 97.62 & \underline{75.00} & 65.86 & 63.49 & 96.92 \\
    SVG2 & 15.3\% & 51.9 & 1.30$\times$ & 15.11 & 0.514 & 0.442 & 87.60 & 94.48 & 96.64 & 58.33 & 52.91 & 51.89 & 96.21 \\
    SVG-EAR & 17.0\% & 62.9 & 1.07$\times$ & \underline{21.72} & \underline{0.767} & \textbf{0.166} & \underline{93.23} & \underline{95.60} & \textbf{98.02} & \underline{69.44} & \underline{67.19} & \underline{64.96} & \underline{97.41} \\
    \rowcolor{glanceRow}
    \textbf{GlanceAttn (Ours)} & 19.0\% & \textbf{40.2} & \textbf{1.67$\times$} & \textbf{21.94} & \textbf{0.769} & \underline{0.170} & \textbf{93.89} & \textbf{95.88} & \underline{97.98} & \underline{69.44} & \textbf{67.64} & \textbf{65.96} & \textbf{97.42} \\
    \midrule
    \multicolumn{14}{l}{\textbf{Wan2.2-TI2V-5B} \textit{(704$\times$1280, 121 frames, 50 steps)}} \\
    \midrule
    \rowcolor{denseRow}
    \textcolor{denseText}{Dense} & \textcolor{denseText}{100\%} & \textcolor{denseText}{127.6} & \textcolor{denseText}{1.00$\times$} & \textcolor{denseText}{--} & \textcolor{denseText}{--} & \textcolor{denseText}{--} & \textcolor{denseText}{94.28} & \textcolor{denseText}{96.74} & \textcolor{denseText}{98.56} & \textcolor{denseText}{69.44} & \textcolor{denseText}{67.13} & \textcolor{denseText}{67.19} & \textcolor{denseText}{97.64} \\
    SpargeAttn & 22.0\% & 93.5 & 1.36$\times$ & 16.82 & 0.615 & 0.328 & 92.24 & 96.08 & 98.26 & \underline{70.83} & 65.27 & 63.79 & 97.34 \\
    Sol-Attn & 22.7\% & \underline{91.2} & \underline{1.40$\times$} & 18.11 & 0.674 & 0.262 & 93.42 & 96.21 & 98.29 & 73.61 & 65.99 & 66.19 & 97.44 \\
    PISA & 21.6\% & 96.2 & 1.33$\times$ & 17.93 & 0.674 & 0.268 & 93.40 & 96.31 & 98.27 & 72.22 & 65.94 & \textbf{66.44} & 97.39 \\
    SVG2 & 15.4\% & 105.2 & 1.21$\times$ & 17.12 & 0.608 & 0.347 & 89.13 & 95.19 & 98.19 & 58.33 & 62.02 & 59.41 & \underline{97.66} \\
    SVG-EAR & 17.1\% & 121.2 & 1.05$\times$ & \underline{21.75} & \underline{0.791} & \underline{0.155} & \underline{93.63} & \underline{96.35} & \textbf{98.55} & \underline{68.06} & \textbf{67.02} & 66.23 & \textbf{97.79} \\
    \rowcolor{glanceRow}
    \textbf{GlanceAttn (Ours)} & 19.0\% & \textbf{90.6} & \textbf{1.41$\times$} & \textbf{22.18} & \textbf{0.799} & \textbf{0.145} & \textbf{93.97} & \textbf{96.39} & \underline{98.51} & \textbf{69.44} & \underline{66.90} & \underline{66.42} & 97.64 \\
    \bottomrule
  \end{tabular}
  \endgroup
  \vskip -0.08in
\end{table*}

\textbf{Implementation and static GPU execution.}\hspace{0.5em}To map contiguous blocks to local 3D neighborhoods, we permute video tokens along a 3D Morton curve before attention and invert it afterward ($n = 64$, $G = 8$).
Warm-up steps ($\beta_s = 1$) call dense attention directly; at sparse steps, fixed densities $\delta_{s,\cdot,\cdot}$ keep tensor shapes constant so each layer runs as a static CUDA Graph without online clustering, layout planning, or CPU--GPU synchronization.
Virtual-KV construction and unified attention are written in CuTe DSL for Hopper GPUs with asynchronous TMA loads and \texttt{bf16} Tensor Core multiplications accumulated in \texttt{fp32}; computing $b_{g,j}$ in Eq.~\eqref{eq:virtual_kv} from the rounded \texttt{bf16} key $\tilde{k}_{g,j}$ preserves $\ln Z_{g,j}$ to \texttt{fp32} precision at $\bar{q}_g$.

\section{Experiments}
\label{sec:experiments}

\subsection{Experimental Setup}
\label{sec:exp_setup}

\textbf{Models and evaluation protocol.}\hspace{0.5em}We evaluate six video DiTs: 50-step Wan2.1-1.3B and Wan2.2-TI2V-5B~\citep{wan2025} (Table~\ref{tab:main_small}), 720p 50-step HunyuanVideo-13B~\citep{kong2024hunyuanvideo} and Wan2.1-14B (Table~\ref{tab:main_large}), and 720p distilled 4-step LightX2V Wan2.1-14B and 6-step FastHunyuan (Table~\ref{tab:main_dmd}).
Following ESTRA~\citep{liu2026estra}, all models run on 251 GPT-4o enhanced VBench prompts~\citep{huang2024vbench} (seed 42).
On 50-step models, all sparse methods keep the first 5 steps dense and most baselines keep 1--2 initial layers dense per official recipes, whereas GlanceAttn applies its offline table to all layers; on distilled models, all methods keep step 0 dense, and only Sol-Attn and GlanceAttn sparsify every layer after it. Dense uses PyTorch's cuDNN backend ($>1.5\times$ faster on H200 than FlashAttention). Padded text tokens are stripped before attention on Hunyuan models, and latencies are measured in isolated single-H200 runs.

\begin{figure}[!b]
  \centering
  \includegraphics[width=\columnwidth]{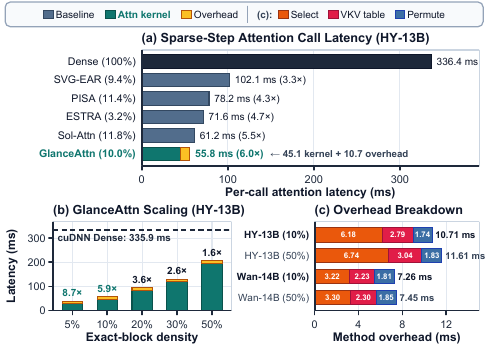}
  \vspace{-0.16in}
  \caption{\textbf{Attention kernel latency and overhead breakdown} (720p, H200).
    \textbf{(a)} Sparse-step per-call attention latency on HunyuanVideo-13B, with GlanceAttn split into attention kernel and method overhead (parentheses: sparse-step density).
    \textbf{(b)} GlanceAttn single-call scaling across densities.
    \textbf{(c)} Fine-grained breakdown of GlanceAttn's method overhead.}
  \label{fig:kernel_eff}
\end{figure}

\textbf{Baselines.}\hspace{0.5em}Across all six models, we compare against fixed-block baselines Sol-Attn~\citep{li2026solattn} and PISA~\citep{li2026pisa} and clustering-based SVG-EAR~\citep{zhou2026svgear}, plus clustering-based ESTRA~\citep{liu2026estra} on the two 720p 50-step models and uncompensated SpargeAttn~\citep{zhang2025spargeattn} ($\text{top-}k = 0.1$) and SVG2~\citep{yang2025svg2} on small- and medium-scale models.
We set each baseline's sparsity so that it runs no faster than GlanceAttn on every model, giving it equal or more runtime. PISA and ESTRA use densities $0.10$ and $0.03$, and SVG-EAR and SVG2 use $\text{top\_p} = 0.3$ (minimum cluster ratio $0.03$ at 720p, $0.02$ otherwise). Sol-Attn uses threshold multiplier $\tau = 2.0$ on Wan2.1-1.3B and Wan2.2-TI2V-5B, $1.8$ on HunyuanVideo-13B, $2.5$ on Wan2.1-14B, $1.5$ on LightX2V, and $1.3$ on FastHunyuan.
GlanceAttn uses $\beta_{\min} = 4\%$ with sparse budget $\rho = 0.10$ ($19.0\%$ overall density on 50-step models, $25.0\%$ on FastHunyuan) and $\rho = 0.15$ on LightX2V ($36.3\%$). SpargeAttn runs in top-$k$ mode ($0.1$) without stage-2 thresholding on H200.

% =============================================================================
% TABLE 2: LARGE-SCALE 720P MODELS (COMPLETE 251-PROMPT RESULTS)
% =============================================================================
\begin{table*}[t]
  \caption{\textbf{Main results on large-scale 720p video DiTs.} Same protocol and marking as Table~\ref{tab:main_small}.}
  \label{tab:main_large}
  \centering
  \begingroup
  \footnotesize
  \setlength{\tabcolsep}{2.5pt}
  \renewcommand{\arraystretch}{1.05}
  \setlength{\aboverulesep}{0pt}
  \setlength{\belowrulesep}{0pt}
  \begin{tabular}{l ccc ccc ccccccc}
    \toprule
    \multirow{2}{*}{\textbf{Method}}
      & \multicolumn{3}{c}{\textbf{Efficiency}}
      & \multicolumn{3}{c}{\textbf{Dense Fidelity}}
      & \multicolumn{7}{c}{\textbf{VBench Quality ($\times 100$)}} \\
    \cmidrule(lr){2-4} \cmidrule(lr){5-7} \cmidrule(lr){8-14}
      & Dens. & Time (s) & Speedup
      & PSNR$\uparrow$ & SSIM$\uparrow$ & LPIPS$\downarrow$
      & Subj.$\uparrow$ & BG$\uparrow$ & Motion$\uparrow$ & Dyn. & Aesth.$\uparrow$ & Imag.$\uparrow$ & Flicker$\uparrow$ \\
    \midrule
    \multicolumn{14}{l}{\textbf{HunyuanVideo-13B} \textit{(720p, 129 frames, 50 steps)}} \\
    \midrule
    \rowcolor{denseRow}
    \textcolor{denseText}{Dense} & \textcolor{denseText}{100\%} & \textcolor{denseText}{1254.3} & \textcolor{denseText}{1.00$\times$} & \textcolor{denseText}{--} & \textcolor{denseText}{--} & \textcolor{denseText}{--} & \textcolor{denseText}{95.85} & \textcolor{denseText}{97.43} & \textcolor{denseText}{99.06} & \textcolor{denseText}{63.89} & \textcolor{denseText}{67.72} & \textcolor{denseText}{66.71} & \textcolor{denseText}{98.33} \\
    Sol-Attn & 20.6\% & \underline{512.6} & \underline{2.45$\times$} & 19.62 & 0.690 & 0.261 & 95.52 & \underline{97.50} & 98.98 & 75.00 & 67.39 & 65.69 & 98.23 \\
    PISA & 20.3\% & 553.3 & 2.27$\times$ & 21.01 & 0.733 & 0.229 & 95.67 & 97.23 & 98.96 & 66.67 & 67.34 & \textbf{67.17} & 98.20 \\
    SVG-EAR & 18.4\% & 612.6 & 2.05$\times$ & 24.23 & 0.803 & 0.145 & 95.58 & 97.35 & 98.98 & \underline{65.28} & 67.08 & 65.52 & \underline{98.38} \\
    ESTRA & 12.9\% & 528.4 & 2.37$\times$ & \underline{24.47} & \underline{0.817} & \underline{0.140} & \textbf{95.90} & \textbf{97.52} & \textbf{99.11} & \textbf{63.89} & \underline{67.59} & 66.16 & \textbf{98.45} \\
    \rowcolor{glanceRow}
    \textbf{GlanceAttn (Ours)} & 19.0\% & \textbf{499.6} & \textbf{2.51$\times$} & \textbf{28.05} & \textbf{0.884} & \textbf{0.080} & \underline{95.88} & 97.44 & \underline{99.07} & \textbf{63.89} & \textbf{67.63} & \underline{66.33} & 98.35 \\
    \midrule
    \multicolumn{14}{l}{\textbf{Wan2.1-14B} \textit{(720p, 81 frames, 50 steps)}} \\
    \midrule
    \rowcolor{denseRow}
    \textcolor{denseText}{Dense} & \textcolor{denseText}{100\%} & \textcolor{denseText}{1337.4} & \textcolor{denseText}{1.00$\times$} & \textcolor{denseText}{--} & \textcolor{denseText}{--} & \textcolor{denseText}{--} & \textcolor{denseText}{93.03} & \textcolor{denseText}{96.16} & \textcolor{denseText}{98.08} & \textcolor{denseText}{66.67} & \textcolor{denseText}{67.86} & \textcolor{denseText}{68.61} & \textcolor{denseText}{97.43} \\
    Sol-Attn & 19.1\% & \underline{667.0} & \underline{2.01$\times$} & 17.71 & 0.633 & 0.325 & 92.53 & \underline{96.12} & 98.07 & \underline{63.89} & \underline{67.96} & 67.70 & 97.48 \\
    PISA & 21.0\% & 720.0 & 1.86$\times$ & 17.75 & 0.655 & 0.297 & 92.70 & 95.91 & 98.05 & \textbf{66.67} & 67.78 & \textbf{68.16} & 97.30 \\
    SVG-EAR & 18.9\% & 785.4 & 1.70$\times$ & \underline{21.05} & \underline{0.748} & \underline{0.194} & 92.65 & 95.93 & 98.06 & 61.11 & 67.66 & 67.41 & 97.48 \\
    ESTRA & 12.7\% & 715.2 & 1.87$\times$ & 20.38 & 0.716 & 0.256 & \textbf{93.04} & \textbf{96.20} & \textbf{98.19} & 59.72 & 67.28 & 66.52 & \textbf{97.64} \\
    \rowcolor{glanceRow}
    \textbf{GlanceAttn (Ours)} & 19.0\% & \textbf{659.3} & \textbf{2.03$\times$} & \textbf{21.45} & \textbf{0.759} & \textbf{0.185} & \underline{92.98} & 96.03 & \underline{98.16} & \textbf{66.67} & \textbf{68.27} & \underline{67.88} & \underline{97.54} \\
    \bottomrule
  \end{tabular}
  \endgroup
  \vskip -0.08in
\end{table*}

% =============================================================================
% TABLE 3: FEW-STEP DISTILLED MODELS (COMPLETE 251-PROMPT RESULTS)
% =============================================================================
\begin{table*}[t]
  \caption{\textbf{Main results on few-step distilled video DiTs} (step 0 dense for all methods and included in density). Same marking as Table~\ref{tab:main_small}.}
  \label{tab:main_dmd}
  \centering
  \begingroup
  \footnotesize
  \setlength{\tabcolsep}{2.5pt}
  \renewcommand{\arraystretch}{1.05}
  \setlength{\aboverulesep}{0pt}
  \setlength{\belowrulesep}{0pt}
  \begin{tabular}{l ccc ccc ccccccc}
    \toprule
    \multirow{2}{*}{\textbf{Method}}
      & \multicolumn{3}{c}{\textbf{Efficiency}}
      & \multicolumn{3}{c}{\textbf{Dense Fidelity}}
      & \multicolumn{7}{c}{\textbf{VBench Quality ($\times 100$)}} \\
    \cmidrule(lr){2-4} \cmidrule(lr){5-7} \cmidrule(lr){8-14}
      & Dens. & Time (s) & Speedup
      & PSNR$\uparrow$ & SSIM$\uparrow$ & LPIPS$\downarrow$
      & Subj.$\uparrow$ & BG$\uparrow$ & Motion$\uparrow$ & Dyn. & Aesth.$\uparrow$ & Imag.$\uparrow$ & Flicker$\uparrow$ \\
    \midrule
    \multicolumn{14}{l}{\textbf{LightX2V Wan2.1-14B} \textit{(720$\times$1280, 81 frames, 4 steps, no CFG)}} \\
    \midrule
    \rowcolor{denseRow}
    \textcolor{denseText}{Dense} & \textcolor{denseText}{100\%} & \textcolor{denseText}{53.5} & \textcolor{denseText}{1.00$\times$} & \textcolor{denseText}{--} & \textcolor{denseText}{--} & \textcolor{denseText}{--} & \textcolor{denseText}{95.98} & \textcolor{denseText}{96.31} & \textcolor{denseText}{97.88} & \textcolor{denseText}{58.33} & \textcolor{denseText}{70.45} & \textcolor{denseText}{71.36} & \textcolor{denseText}{95.05} \\
    Sol-Attn & 38.8\% & 33.2 & 1.61$\times$ & 18.66 & 0.691 & 0.182 & \textbf{96.04} & \textbf{96.40} & \textbf{97.98} & \textbf{58.33} & \underline{70.58} & \underline{71.65} & 95.09 \\
    PISA & 34.2\% & \underline{32.2} & \underline{1.66$\times$} & 17.95 & 0.660 & 0.206 & 95.97 & 96.36 & \underline{97.97} & \underline{56.94} & 70.42 & 71.28 & 95.06 \\
    SVG-EAR & 32.8\% & 46.8 & 1.14$\times$ & \underline{21.28} & \underline{0.791} & \underline{0.118} & \underline{96.01} & \underline{96.37} & 97.90 & \underline{56.94} & \textbf{70.65} & 71.32 & \textbf{95.20} \\
    \rowcolor{glanceRow}
    \textbf{GlanceAttn (Ours)} & 36.3\% & \textbf{31.7} & \textbf{1.69$\times$} & \textbf{22.22} & \textbf{0.814} & \textbf{0.099} & \textbf{96.04} & 96.16 & 97.94 & \underline{59.72} & 70.35 & \textbf{71.72} & \underline{95.11} \\
    \midrule
    \multicolumn{14}{l}{\textbf{FastHunyuan} \textit{(720$\times$1280, 125 frames, 6 steps)}} \\
    \midrule
    \rowcolor{denseRow}
    \textcolor{denseText}{Dense} & \textcolor{denseText}{100\%} & \textcolor{denseText}{144.5} & \textcolor{denseText}{1.00$\times$} & \textcolor{denseText}{--} & \textcolor{denseText}{--} & \textcolor{denseText}{--} & \textcolor{denseText}{95.58} & \textcolor{denseText}{96.59} & \textcolor{denseText}{99.06} & \textcolor{denseText}{51.39} & \textcolor{denseText}{65.74} & \textcolor{denseText}{69.04} & \textcolor{denseText}{97.92} \\
    Sol-Attn & 31.2\% & 71.1 & 2.03$\times$ & 15.83 & 0.542 & 0.369 & 95.06 & \textbf{96.53} & \textbf{99.02} & 54.17 & 64.50 & 67.80 & \underline{97.93} \\
    PISA & 26.2\% & \underline{70.2} & \underline{2.06$\times$} & 15.28 & 0.517 & 0.400 & 94.41 & 96.16 & 98.76 & 55.56 & 64.56 & 68.18 & 97.70 \\
    SVG-EAR & 25.2\% & 94.0 & 1.54$\times$ & \underline{17.81} & \underline{0.620} & \underline{0.283} & \underline{95.29} & \textbf{96.53} & 98.98 & \underline{50.00} & \underline{65.13} & \textbf{68.63} & \textbf{97.99} \\
    \rowcolor{glanceRow}
    \textbf{GlanceAttn (Ours)} & 25.0\% & \textbf{64.2} & \textbf{2.25$\times$} & \textbf{21.55} & \textbf{0.765} & \textbf{0.175} & \textbf{95.38} & \underline{96.38} & \underline{99.00} & \textbf{51.39} & \textbf{65.52} & \underline{68.49} & 97.92 \\
    \bottomrule
  \end{tabular}
  \endgroup
  \vskip -0.08in
\end{table*}

\begin{figure*}[t]
  \centering
  \includegraphics[width=\textwidth]{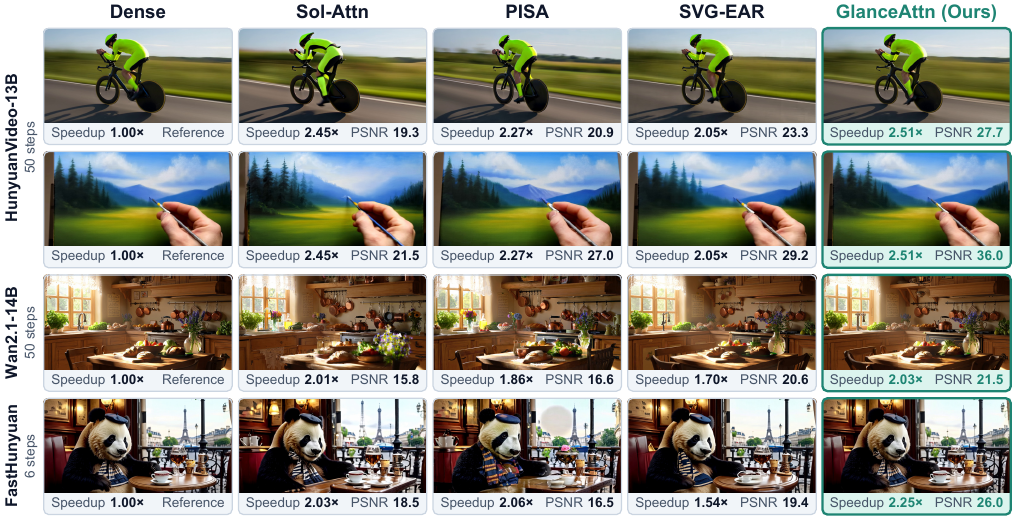}
  \vspace{-0.15in}
  \caption{\textbf{Qualitative comparison on 720p models.} Each row shows the same frame of one video; labels give each method's speedup on that model and its PSNR in dB against Dense on that video.
    Sol-Attn and PISA alter the subject or the scene layout, while GlanceAttn stays closest to Dense at the highest speedup.}
  \label{fig:qualitative}
\end{figure*}

\begin{table*}[t]
  \caption{\textbf{Component $2 \times 2$ ablation on 6-step FastHunyuan} (step 0 dense; $25.0\%$ overall density). Same marking as Table~\ref{tab:main_small}.}
  \label{tab:ablation_2x2}
  \centering
  \begingroup
  \footnotesize
  \setlength{\tabcolsep}{2.55pt}
  \renewcommand{\arraystretch}{1.05}
  \setlength{\aboverulesep}{0pt}
  \setlength{\belowrulesep}{0pt}
  \begin{tabular}{ll cc ccc ccccccc}
    \toprule
    \multirow{2}{*}{\textbf{Allocation}} & \multirow{2}{*}{\textbf{Compensation}}
      & \multicolumn{2}{c}{\textbf{Efficiency}}
      & \multicolumn{3}{c}{\textbf{Dense Fidelity}}
      & \multicolumn{7}{c}{\textbf{VBench Quality ($\times 100$)}} \\
    \cmidrule(lr){3-4} \cmidrule(lr){5-7} \cmidrule(lr){8-14}
      & & Time (s) & Speedup
      & PSNR$\uparrow$ & SSIM$\uparrow$ & LPIPS$\downarrow$
      & Subj.$\uparrow$ & BG$\uparrow$ & Motion$\uparrow$ & Dyn. & Aesth.$\uparrow$ & Imag.$\uparrow$ & Flicker$\uparrow$ \\
    \midrule
    \rowcolor{denseRow}
    \multicolumn{2}{l}{\textcolor{denseText}{Dense (100\% density)}} & \textcolor{denseText}{144.5} & \textcolor{denseText}{1.00$\times$} & \textcolor{denseText}{--} & \textcolor{denseText}{--} & \textcolor{denseText}{--} & \textcolor{denseText}{95.58} & \textcolor{denseText}{96.59} & \textcolor{denseText}{99.06} & \textcolor{denseText}{51.39} & \textcolor{denseText}{65.74} & \textcolor{denseText}{69.04} & \textcolor{denseText}{97.92} \\
    Uniform & Mean & \underline{63.3} & \underline{2.28$\times$} & 15.19 & 0.514 & 0.403 & 94.41 & 96.20 & 98.93 & 55.56 & 65.10 & 66.98 & \textbf{98.04} \\
    Uniform & Virtual-KV & 64.4 & 2.24$\times$ & 16.46 & 0.565 & 0.343 & \underline{95.02} & \textbf{96.41} & \underline{98.96} & 55.56 & \textbf{65.55} & \textbf{68.79} & 97.87 \\
    Offline & Mean & \textbf{63.1} & \textbf{2.29$\times$} & \underline{18.48} & \underline{0.643} & \underline{0.259} & 94.91 & 96.28 & 98.88 & \underline{48.61} & 64.17 & 67.12 & 97.87 \\
    \rowcolor{glanceRow}
    \textbf{Offline} & \textbf{Virtual-KV} & 64.2 & 2.25$\times$ & \textbf{21.55} & \textbf{0.765} & \textbf{0.175} & \textbf{95.38} & \underline{96.38} & \textbf{99.00} & \textbf{51.39} & \underline{65.52} & \underline{68.49} & \underline{97.92} \\
    \bottomrule
  \end{tabular}
  \endgroup
  \vskip -0.08in
\end{table*}

\textbf{Metrics.}\hspace{0.5em}We report denoising latency, speedup over Dense, overall attention density (including warm-up), and dense-reference PSNR, SSIM, and LPIPS averaged over all 251 prompts, plus seven VBench metrics ($\times 100$) on official subsets (Flicker over all prompts): Subject and Background Consistency (Subj., BG), Motion Smoothness (Motion), Dynamic Degree (Dyn.), Aesthetic and Imaging Quality (Aesth., Imag.), and Temporal Flickering (Flicker).
On Dyn., proximity to Dense reflects faithful motion (motion loss lowers it; jitter inflates it).

\subsection{Main Results}
\label{sec:exp_main}

Across all six models (Tables~\ref{tab:main_small}--\ref{tab:main_dmd}), GlanceAttn achieves both the lowest latency and the highest PSNR and SSIM among sparse methods, ranking first or second on 34 of 42 VBench entries (Figure~\ref{fig:pareto}). Figure~\ref{fig:kernel_eff} analyzes its runtime breakdown and kernel scaling, and Figure~\ref{fig:qualitative} compares generated frames.

\textbf{Small- and medium-scale 50-step models (Table~\ref{tab:main_small}).}\hspace{0.5em}On Wan2.1-1.3B and Wan2.2-TI2V-5B, shorter token sequences make runtime overhead immediately visible in end-to-end latency.
Uncompensated methods degrade sharply: SpargeAttn drops to $15.90$ and $16.82\text{ dB}$ PSNR, while SVG2 falls to $15.11$ and $17.12\text{ dB}$ and loses motion ($58.33$ Dyn.).
Sol-Attn and PISA keep their speed ($1.57\times$--$1.61\times$ and $1.33\times$--$1.40\times$ on the two models) by approximating skipped blocks around unweighted means, but leave PSNR $3.89$--$4.51\text{ dB}$ below GlanceAttn. SVG-EAR's cluster compensation recovers PSNR ($21.72$ and $21.75\text{ dB}$), yet online k-means and layout planning consume nearly all the time sparsity saves, leaving only $1.07\times$ and $1.05\times$.
GlanceAttn avoids this trade-off, running $56\%$ and $34\%$ faster than SVG-EAR ($1.67\times$ and $1.41\times$) at the best PSNR ($21.94$ and $22.18\text{ dB}$), SSIM, and Subject and Background Consistency. Wan2.2-TI2V-5B's stronger VAE compression shrinks the attention share and achievable speedup.

\textbf{Large-scale 720p 50-step models (Table~\ref{tab:main_large}).}\hspace{0.5em}On HunyuanVideo-13B, GlanceAttn reaches $2.51\times$ end-to-end speedup at $28.05\text{ dB}$ PSNR and $0.080$ LPIPS, gaining $+8.43\text{ dB}$ over Sol-Attn and $+7.04\text{ dB}$ over PISA at higher speed. On Wan2.1-14B, it reaches $2.03\times$, beating both by $+3.74$ and $+3.70\text{ dB}$.
Against clustering baselines, it saves $113.0$ and $126.1\text{ s}$ over SVG-EAR ($+3.82$ and $+0.40\text{ dB}$ PSNR) and beats ESTRA by $28.8$ and $55.9\text{ s}$ at $+3.58$ and $+1.07\text{ dB}$ higher PSNR.
On VBench, GlanceAttn tracks Dense and matches Dynamic Degree ($63.89$, $66.67$), while Sol-Attn inflates ($75.00$) and SVG-EAR and ESTRA dampen it ($61.11$, $59.72$).

\textbf{Kernel latency and overhead breakdown (Figure~\ref{fig:kernel_eff}).}\hspace{0.5em}In the 45 sparse steps of HunyuanVideo-13B (Figure~\ref{fig:kernel_eff}a), GlanceAttn cuts per-call attention latency from $336.4\text{ ms}$ to $55.8\text{ ms}$ ($6.0\times$ at $10.0\%$ sparse density; $225.5 \to 37.3\text{ ms}$, also $6.0\times$, on Wan2.1-14B), outpacing SVG-EAR ($102.1\text{ ms}$ at $9.4\%$) and ESTRA ($71.6\text{ ms}$ at $3.2\%$) whose online clustering and planning inflate call time.
Across $5\%$--$50\%$ density (Figure~\ref{fig:kernel_eff}b--c), our Hopper CuTe main kernel ($533\text{ TFLOP/s}$ on exact tiles, matching \texttt{fp32} Virtual-KV output within $10^{-4}$) scales linearly with density ($5.9\times$ full-call speedup at $10\%$, $8.7\times$--$8.9\times$ at $5\%$), while extra overhead stays nearly constant ($10.7$--$11.6\text{ ms}$ on HunyuanVideo-13B; $7.3$--$7.5\text{ ms}$ on Wan2.1-14B), with Virtual-KV table build taking only $2.2$--$3.0\text{ ms}$ ($<1\%$ of Dense).

\textbf{Few-step distilled models (Table~\ref{tab:main_dmd}).}\hspace{0.5em}Distilled models strictly test sparse attention: errors cannot be corrected over dozens of steps, nor clustering overhead amortized.
GlanceAttn reaches $1.69\times$ at $22.22\text{ dB}$ PSNR on 4-step LightX2V Wan2.1-14B, gaining $+4.27\text{ dB}$ over PISA and $+3.56\text{ dB}$ over Sol-Attn. On 6-step FastHunyuan, the gain widens to $+6.27$ and $+5.72\text{ dB}$ at $2.25\times$.
Against SVG-EAR it runs $48\%$ and $46\%$ faster on the two models while improving PSNR by $+0.94$ and $+3.74\text{ dB}$.
On LightX2V all methods stay within $0.4$ of Dense on continuous VBench metrics; on FastHunyuan GlanceAttn stays within $0.55$, while PISA and Sol-Attn drop $\approx 1.2$ on Subject, Aesthetic, or Imaging Quality.

\subsection{Ablation Study}
\label{sec:exp_ablation}

Table~\ref{tab:ablation_2x2} presents a $2 \times 2$ ablation on FastHunyuan across all 251 prompts. All four sparse variants share the same Hopper kernel, online top-$k_{l,h}$ selector, and $25.0\%$ overall density ($10\%$ average over steps 1--5), differing only in schedule (\emph{Uniform} at $10\%$ per head vs. GlanceAttn's \emph{Offline} table) and compensation (\emph{Mean} vs. \emph{Virtual-KV}).
\emph{Uniform + Mean} ($15.19\text{ dB}$, $2.28\times$) aligns with Sol-Attn in Table~\ref{tab:main_dmd} ($15.83\text{ dB}$ at $31.2\%$).

\textbf{Super-additive gains.}\hspace{0.5em}Starting from \emph{Uniform + Mean} ($15.19\text{ dB}$), Virtual-KV alone adds $+1.27\text{ dB}$, the Offline table alone $+3.29\text{ dB}$, and together they reach $21.55\text{ dB}$, a $+6.36\text{ dB}$ gain exceeding the $+4.56\text{ dB}$ sum of parts.
On top of the offline table, Virtual-KV adds $+3.07\text{ dB}$, over double its gain under uniform density. Uniform density starves sensitive heads of exact blocks, causing layout drift that better compensation cannot fix, whereas the offline table protects them and drives insensitive heads and late steps to a few percent density, where Virtual KVs pay off most.

\textbf{Perceptual quality and runtime cost.}\hspace{0.5em}On VBench, Virtual-KV restores sharpness (Imaging Quality $66.98$--$67.12 \to 68.49$--$68.79$, vs. $69.04$ for Dense), and the full method yields the best Subject Consistency ($95.38$) and Motion Smoothness ($99.00$) while matching Dense on Dynamic Degree and Flickering.
Across all four rows, denoising time stays within $63.1$--$64.4\text{ s}$. The offline table has zero runtime cost and Virtual KVs add $\approx 1.1\text{ s}$ per video, so the $+6.36\text{ dB}$ gain comes without extra compute.

\section{Conclusion}
\label{sec:conclusion}

We presented \textbf{GlanceAttn}: moving mean compensation's tangent point from the zero query to a local group query turns each skipped block into a Virtual KV, while offline per-head budgets let each sparse layer run as a static CUDA Graph.
Across six video DiTs it reaches $2.51\times$ speedup at higher PSNR than fixed-block and clustering methods. Limitations include per-model profiling, Hopper-specific kernels, and slight softening of fine details at high sparsity.

% =============================================================================
% IMPACT STATEMENT & REFERENCES
% =============================================================================
\section*{Impact Statement}
This paper presents work whose goal is to advance the field of Machine Learning by accelerating inference in video diffusion models. There are many potential societal consequences of our work, none of which we feel must be specifically highlighted here.

\bibliography{references}
\bibliographystyle{icml2027}

\end{document}